\documentclass[sigconf,screen]{acmart}
\setcopyright{none}
\renewcommand\footnotetextcopyrightpermission[1]{}
\acmConference[WWW '27]{The ACM Web Conference 2027}{May 10--14, 2027}{Dublin, Ireland}
\acmYear{2027}
\acmDOI{}\acmISBN{}
\usepackage{graphicx}
\usepackage{tabularx}
\usepackage[nointegrals]{wasysym}
\newcolumntype{Y}{>{\raggedright\arraybackslash}X}
\newcommand{\yes}{$\checkmark$}
\newcommand{\partlysupported}{\LEFTcircle}
\newcommand{\no}{---}

\begin{document}
\title{PTT-Lab: A Platform for Multi-Granularity Personalized Turing Tests}

\author{Shuo Miao}
\affiliation{%
  \institution{DCST, Tsinghua University}
  \city{Beijing}
  \country{China}
}
\affiliation{%
  \institution{Quan Cheng Laboratory}
  \city{Jinan}
  \country{China}
}
\email{miaos22@mails.tsinghua.edu.cn}

\author{Peizhen Sun}
\affiliation{%
  \institution{DCST, Tsinghua University}
  \city{Beijing}
  \country{China}
}
\email{spz25@mails.tsinghua.edu.cn}

\author{Yueyue Wu}
\authornote{Corresponding author.}
\affiliation{%
  \institution{Quan Cheng Laboratory}
  \city{Jinan}
  \country{China}
}
\affiliation{%
  \institution{LCG, Tsinghua University}
  \city{Beijing}
  \country{China}
}
\email{wuyueyue@mail.tsinghua.edu.cn}

\author{Yiqun Liu}
\affiliation{%
  \institution{Quan Cheng Laboratory}
  \city{Jinan}
  \country{China}
}
\affiliation{%
  \institution{DCST, Tsinghua University}
  \city{Beijing}
  \country{China}
}
\email{yiqunliu@tsinghua.edu.cn}

\begin{abstract}

As large language models (LLMs) increasingly serve as personalized assistants and agents, their ability to faithfully simulate specific individuals becomes an important yet difficult-to-evaluate capability. We introduce the \textbf{Personalized Turing Test (PTT)}, a human-centered evaluation mechanism for assessing individual social simulation, in which authentic materials and AI-generated simulations of a named individual are distinguished through blinded comparison. To operationalize this mechanism in an initial professional setting, we develop \textbf{PTT-Lab}\footnote{Code and web interface demonstration are publicly available at
\url{https://github.com/DavidMiao1127/PTT-Lab} and
\url{https://davidmiao1127.github.io/PTT-Lab-Demo/}.}, a web-based annotation platform designed for academic writing. A corpus of 21 authors across five professional domains in Chinese and English is used to support evaluation across three simulation granularities and three information exposure levels. Outputs from a number of recent individual-simulation methods are included as evaluation baselines, while customized tasks can also be accommodated under the same protocol. Evaluators provide source judgments, confidence ratings, and evidence-grounded explanations, which are linked to textual evidence and interaction records for subsequent inspection. Together, PTT and PTT-Lab provide a unified evaluation mechanism and extensible infrastructure for systematic, human-centered research on individual social simulation.

\end{abstract}
\maketitle

\begin{table*}[t]
\caption{Comparison of PTT-Lab and other Turing-test-oriented platforms.
\yes{} Supported, \partlysupported{} partially supported,
\no{} not supported.}
\label{tab:tools}
\centering\footnotesize
\setlength{\tabcolsep}{2.5pt}
\renewcommand{\arraystretch}{1.12}
\begin{tabularx}{\textwidth}{@{}p{94pt}Y*{7}{>{\centering\arraybackslash}p{42pt}}@{}}
\toprule
Platform
& Test modality
& Personalized\newline simulation
& Multi-\newline granularity
& Information\newline exposure
& Confidence \&\newline rationale
& Interaction\newline records
& Researcher\newline inspection
& Customized\newline evaluation\\
\midrule
Turing Test Live~\cite{jones2026large}
& Live text conversation (three-party)
& \partlysupported & \no & \no & \yes
& \partlysupported & \no & \partlysupported\\

Human or Not?~\cite{jannai2023human}
& Live text chat
& \partlysupported & \no & \no & \no
& \partlysupported & \no & \no\\

Bot or Not?~\cite{botornotLancaster}
& Text / Speech / Music
& \no & \no & \no & \yes
& \partlysupported & \no & \no\\

BotOrNot~\cite{hanschmann2022botorNot}
& Live text chat
& \partlysupported & \no & \no & \yes
& \partlysupported & \no & \yes\\

Minimal Turing Experiment~\cite{mcdonnellMinimalTuring}
& Single-word text
& \no & \no & \no & \no
& \no & \no & \no\\

\textbf{PTT-Lab (ours)}
& \textbf{Academic Text}
& \yes & \yes & \yes & \yes
& \yes & \yes & \yes\\
\bottomrule
\end{tabularx}
\end{table*}

\vspace{-2pt}
\section{Introduction}
As large language models (LLMs) continue to advance in capability, their applications are expanding beyond general-purpose assistance toward personalized assistants and agents capable of undertaking complex, specialized tasks on behalf of individuals. Such applications increasingly require models to draw on an individual's knowledge, preferences, reasoning patterns, and working practices. Faithful individual simulation therefore holds significant potential: it could extend individuals' own intellectual capabilities, make the knowledge and perspectives of experts accessible across time and place, and facilitate meaningful exchanges among agents representing different intellectual traditions. Realizing these possibilities, however, requires more than task competence: generated outputs must faithfully reflect the target individual's knowledge, reasoning, stance, and expression. Recent research has explored various approaches toward this goal, including persona prompting, historical memory and retrieval, and personalized fine-tuning~\cite{oppu,behaviorchain}.

Yet evaluating whether these methods faithfully simulate a particular individual remains challenging~\cite{guo2026individualturingtestcase}. Task performance, fluency, and text similarity cannot establish whether readers recognize generated outputs as authentic to that person. Inspired by the imitation game~\cite{turing}, we propose the \emph{Personalized Turing Test}, a general evaluation mechanism for assessing the authenticity of individual simulation through blinded human comparison of authentic materials and AI-generated counterparts, with evaluators reporting their judgments, confidence, and supporting evidence. We adopt academic writing as an initial testbed for this mechanism because scholarly publications are abundant and publicly accessible, have traceable authorship, and exhibit rich individual characteristics in conceptual choices, research methods, argumentation, academic positions, and language.

Although several Turing-test-oriented platforms exist (Table~\ref{tab:tools}), they do not fully support the requirements of a \textbf{Personalized Turing Test (PTT)}, particularly individual-specific evaluation, controlled information exposure, and evidence-linked inspection across multiple text granularities. To address this gap, we present \textbf{PTT-Lab}, a web platform for conducting multi-granularity Personalized Turing Tests in academic writing.

Overall, our contributions are threefold: (1) a general evaluation mechanism for individual simulation, incorporating multiple simulation granularities and evaluator information exposure levels to assess individual authenticity; (2) an academic writing testbed comprising a corpus of multiple authors across five domains, together with an end-to-end workflow for constructing evaluation tasks; (3) a reusable and extensible platform for the community, integrating annotator and researcher interfaces to connect blinded judgments, evidence-grounded explanations, and interaction records for systematic inspection and further research.

\vspace{-3pt}
\section{Simulation Design and Evaluation Protocol}

\begin{figure}[t]
\centering
\includegraphics[width=\linewidth]{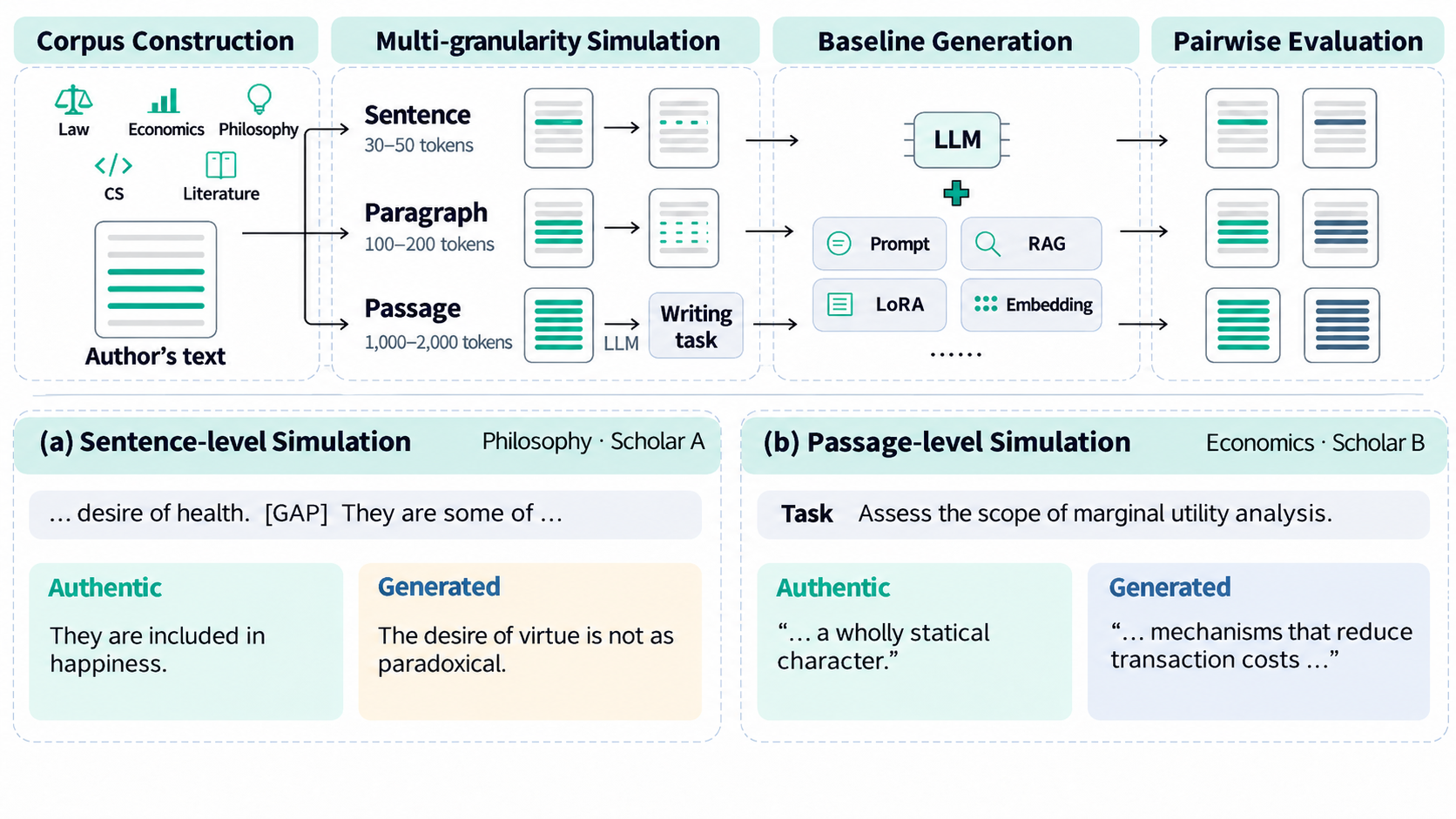}
\caption{Individual simulation pipeline at three granularities.}
\label{fig:pipeline}
\end{figure}

\subsection{Corpus Construction}
The corpus includes Chinese and English papers, monographs, and books, supplemented by reviews and speeches in domains such as computer science. We select well-documented authors with substantial available writings and distinctive intellectual positions, including representatives of established schools of thought. We then select passages with recognizable individual characteristics, excluding formulaic material, survey sections, and prefaces. An overview of the collected corpus is provided in Table~\ref{tab:corpus}. Beyond this curated corpus, the platform also supports direct uploads of authentic--generated text pairs, allowing the same evaluation mechanism to be extended to other academic domains and settings.

\begin{table*}[t]
\caption{Corpus inventory.}
\label{tab:corpus}
\centering
\small
\setlength{\tabcolsep}{4pt}
\begin{tabular*}{\textwidth}{@{\extracolsep{\fill}}llrrrrr}
\toprule
Domain & Category & \#Authors & \#Passages & \#Paragraphs & \#Sentences & Corpus Size (Tokens)\\
\midrule
Law & Social sciences & 4 & 363 & 613 & 800 & 1,987,063\\
Economics & Social sciences & 4 & 383 & 625 & 800 & 2,197,809\\
Philosophy & Humanities and arts & 5 & 441 & 765 & 1,000 & 2,522,616\\
Computer science & Engineering and technology & 3 & 197 & 421 & 600 & 1,146,621\\
Literature & Humanities and arts & 5 & 509 & 772 & 1,000 & 2,310,975\\
\bottomrule
\end{tabular*}
\end{table*}

\vspace{-5pt}
\subsection{Simulation Granularity}
Individual-specific characteristics manifest at different textual scales. We therefore design three simulation granularities (Figure~\ref{fig:pipeline}) to examine how well models capture an individual's writing characteristics, from local linguistic choices to paragraph-level reasoning and overall discourse organization:

\begin{enumerate}
    \setlength{\itemsep}{1pt}
    \setlength{\parsep}{0pt}
    \item \textbf{Sentence-level simulation} (30--50 tokens) generates a missing sentence conditioned on its surrounding paragraph, with one uniquely located authentic sentence withheld. Readers compare two complete paragraphs, with the candidate sentences highlighted, focusing on local wording, syntax, transitions, and stance.

    \item \textbf{Paragraph-level simulation} (100--200 tokens) generates a missing paragraph or contiguous paragraph-level span conditioned on its surrounding textual context. Readers compare two complete contextualized texts, focusing on argument development, methodological choices, and contextual consistency.

    \item \textbf{Passage-level simulation} (1,000--2,000 tokens) generates an independent, self-contained passage in response to a writing prompt derived from a semantically complete passage in the corpus. The prompt preserves the original writing problem, necessary background, and output requirements while removing author and book names, distinctive source wording, and predetermined conclusions. Readers compare the prompt and two complete passages, one authentic and one simulated, focusing on problem organization, conceptual relationships, and overall stance.
\end{enumerate}

\vspace{-3pt}
\subsection{Baseline Selection}
PTT-Lab stores texts generated by eight predefined individual-simulation baselines in its database (Table~\ref{tab:baselines}). For prompt-based methods, experts construct five-field persona profiles and select five representative paragraphs from the reference corpus, covering rhetorical functions such as Motivation, Method, Observation, and Conclusion, guided by CoreSC~\cite{coresc}; biographical profiles are compiled from official institutional sources. For retrieval- and parameter-based methods, evaluation passages and their surrounding contexts are excluded from the original corpus. The remaining texts form the shared reference and training set for RAG indexing and model fine-tuning, respectively, with duplicate and near-duplicate content screened to avoid leakage. The first six methods use three API backbones (Qwen3.8-Plus, DeepSeek-V4.1-Flash, and GPT-6 Sol), while the two parameterized methods share Qwen3-14B. All methods follow consistent output-language and task-length constraints. Researchers can also upload outputs from their own simulation methods, paired with the corresponding authentic texts, for evaluation under the same protocol.

\begin{table}[!t]
\captionsetup{skip=3pt}
\caption{Baseline methods.}
\label{tab:baselines}
\centering\footnotesize
\begin{tabularx}{\linewidth}{@{}lY@{}}
\toprule
Method & Personalization input / mechanism\\
\midrule
No persona & Task only, without author data.\\
Name-only prompting~\cite{interviewsim} & Imitation prompt with author name.\\
Multi-tier persona~\cite{personatwin} & Expert-coded fields, views, methods, argumentation, and style.\\
Biographical profile~\cite{interviewsim} & Profile from official biographies.\\
Few-shot prompting~\cite{interviewsim} & Five expert-selected past paragraphs across rhetorical functions.\\
Personalized RAG~\cite{lamp,interviewsim} & Relevant passages retrieved from author history.\\
User-specific LoRA~\cite{oppu} & One adapter per author on a shared backbone.\\
User embedding~\cite{pplug} & A trainable encoder maps author history to a generation vector.\\
\bottomrule
\end{tabularx}
\end{table}

\vspace{-2pt}
\subsection{Human Evaluation Protocol}
\paragraph{Information Exposure Levels.}
The extent to which evaluators can assess the authenticity of an individual simulation depends partly on how well they know the target individual. With limited information, evaluators may primarily rely on general textual characteristics, such as fluency, naturalness, and generic AI-generated patterns, making their judgments closer to those in a conventional Turing test. As more information about the target individual is provided, evaluators can draw on increasingly specific knowledge of the individual's academic background, research interests, intellectual positions, and writing habits, enabling more individualized assessments. To capture this progression, we define three information exposure levels based on the target-author information made available to evaluators: (1) \textbf{No additional information}, providing only the author's name; (2) \textbf{Basic profile}, providing the author's academic background, research fields, and research directions; and (3) \textbf{Comprehensive profile}, further providing research history, work summaries, and historical writing samples.

\paragraph{Judgments and Explanations.}
In each trial, evaluators are informed of the target author and presented with two texts (A/B), one authentic and one AI-generated, in randomized order. They identify the authentic text and report their confidence on a 1--5 scale. For a subset of trials, evaluators are additionally asked to explain their decisions by identifying the factors that informed their judgments and highlighting supporting text spans. We organize these explanations using a hierarchical taxonomy informed by research on scientific knowledge structures~\cite{science} and academic stance and discourse analysis~\cite{hyland}. It covers three dimensions: \emph{research topic} (problems and objects, methods and technical routes, and core concepts), \emph{academic stance} (theoretical traditions, positions in controversies, and values and normative judgments), and \emph{language style} (terminology and collocations, syntax and paragraph rhythm, rhetoric and tone, and citation practices). This structure enables systematic analysis of both the cues used for identification and the textual evidence supporting each judgment.

\vspace{-2pt}
\section{Platform Overview}
\label{sec:system}

\begin{figure}[t]
\centering
\includegraphics[width=\linewidth]{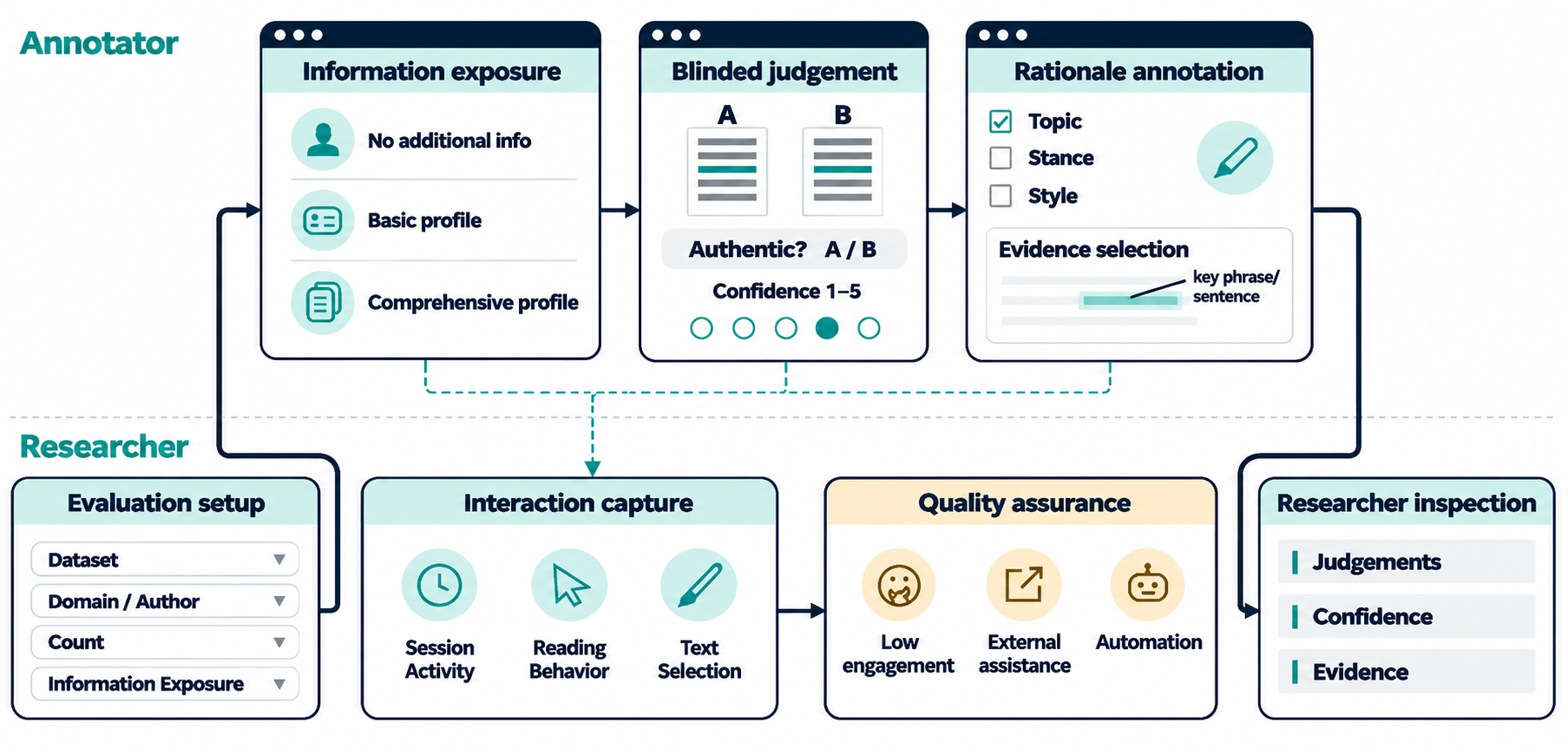}
\caption{PTT-Lab workflow integrating annotator-side evaluation and researcher-side management.}
\Description{Six panels show evaluation setup, participant information exposure, blinded judgment, rationale annotation, interaction capture, and researcher inspection.}
\label{fig:workflow}
\end{figure}

PTT-Lab connects participant-side annotation with researcher-side inspection through a unified web interface (Figure~\ref{fig:workflow}).

\vspace{-5pt}
\subsection{Participant-side Annotation}

\paragraph{Information Exposure.}
Annotators are provided with author information according to their assigned information exposure level, which remains accessible through an on-demand pop-up throughout annotation.

\vspace{-5pt}
\paragraph{Blinded Judgment and Rationale Annotation.}
Authentic and generated candidates are presented side by side in randomized A/B positions. Sentence- and paragraph-level tasks retain full context with target spans highlighted, while passage-level tasks display the writing instruction. After initial judgments, 5\% of trials are selected for rationale annotation, covering correct and incorrect decisions, varying confidence levels, and unusually long dwell times. Participants identify relevant taxonomy factors, explain their judgments, and highlight supporting spans in either candidate, while correctness remains hidden throughout annotation.

\begin{figure*}[t]
\centering
\begin{minipage}[t]{.344\textwidth}
  \centering
  \includegraphics[width=\linewidth]{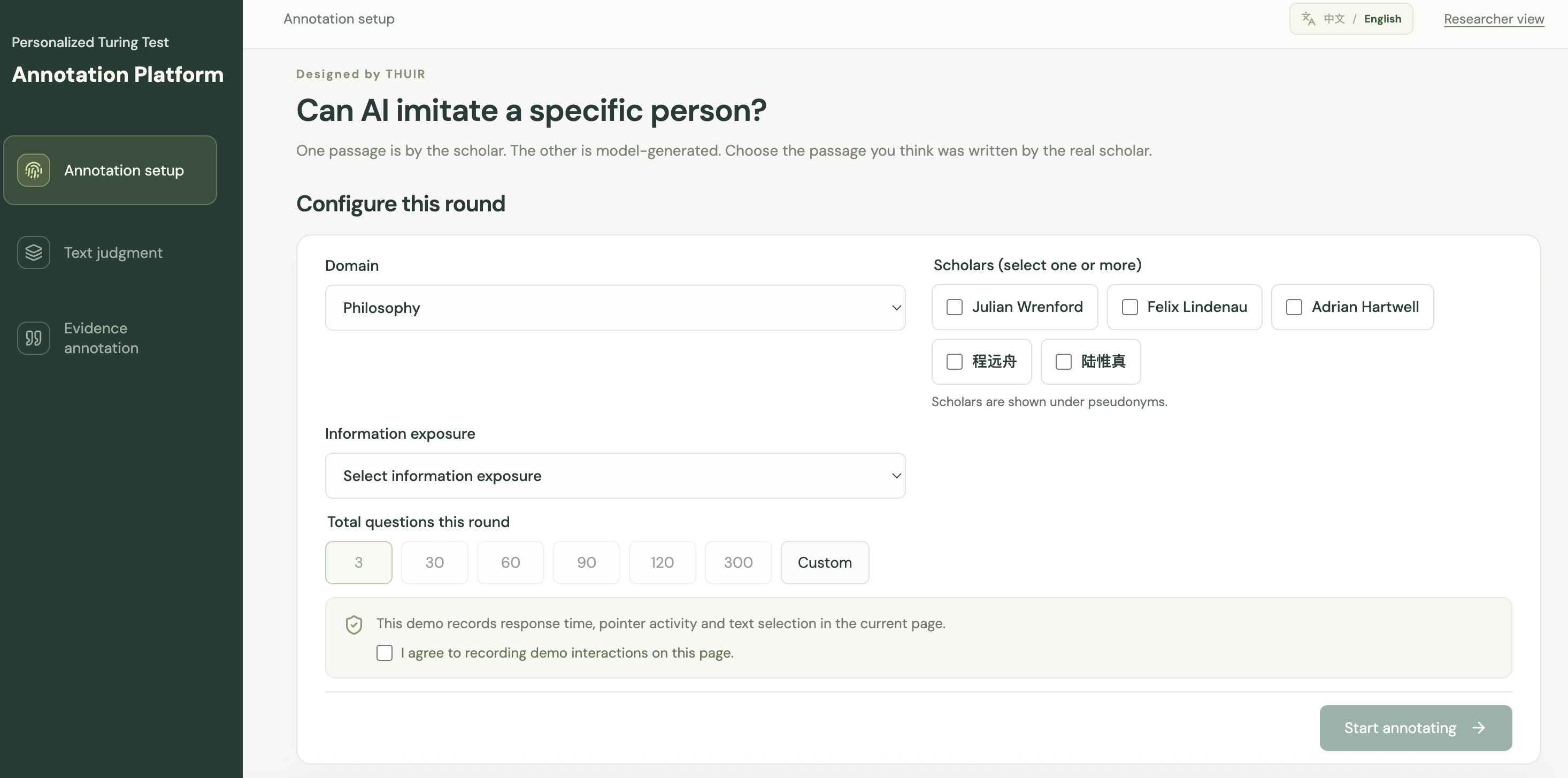}\par
  \vspace{2pt}
  {\small\bfseries (a) Annotation setup}
\end{minipage}\hfill
\begin{minipage}[t]{.346\textwidth}
  \centering
  \includegraphics[width=\linewidth]{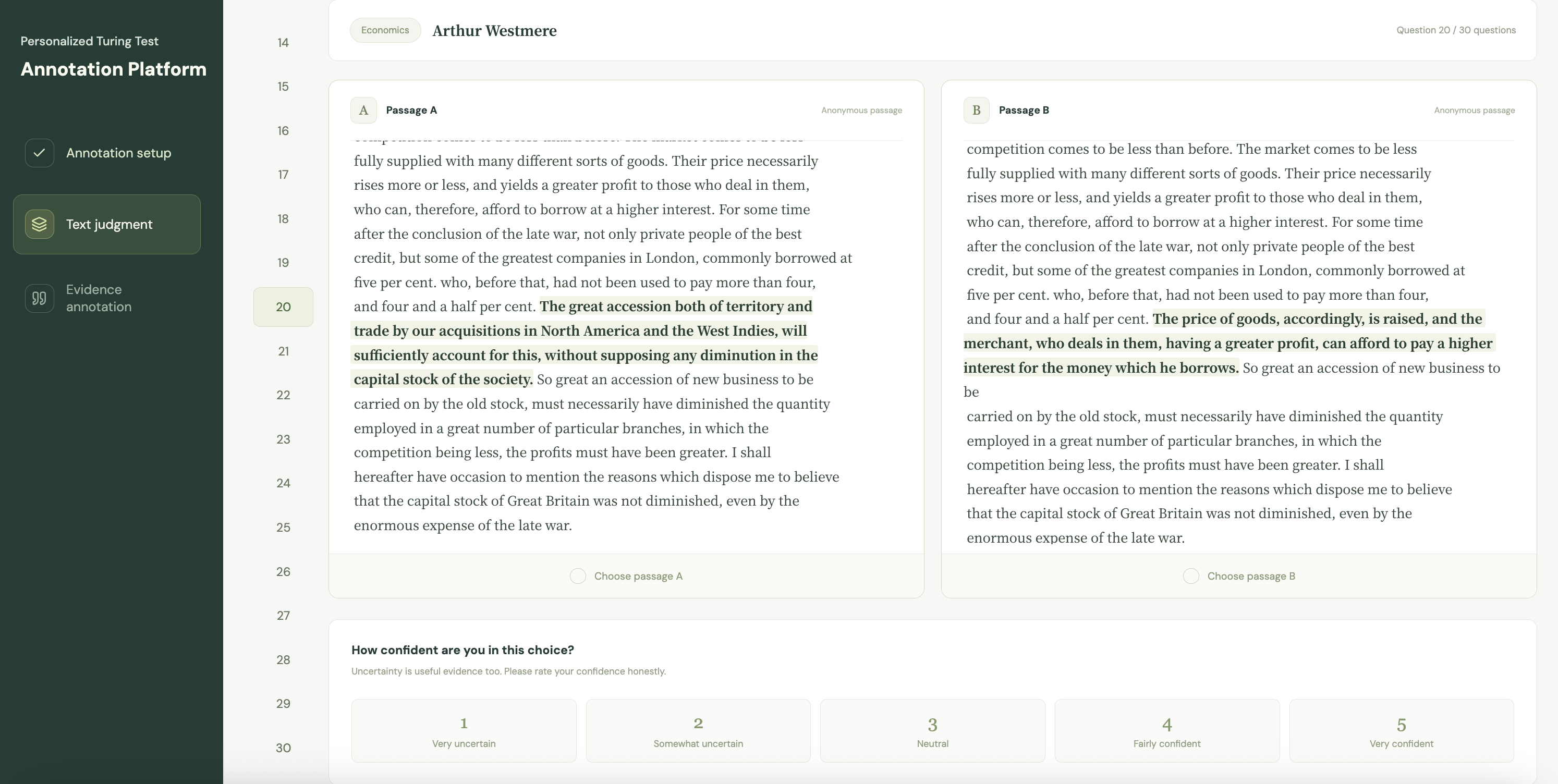}\par
  \vspace{2pt}
  {\small\bfseries (b) Pairwise judgment}
\end{minipage}\hfill
\begin{minipage}[t]{.283\textwidth}
  \centering
  \includegraphics[width=\linewidth]{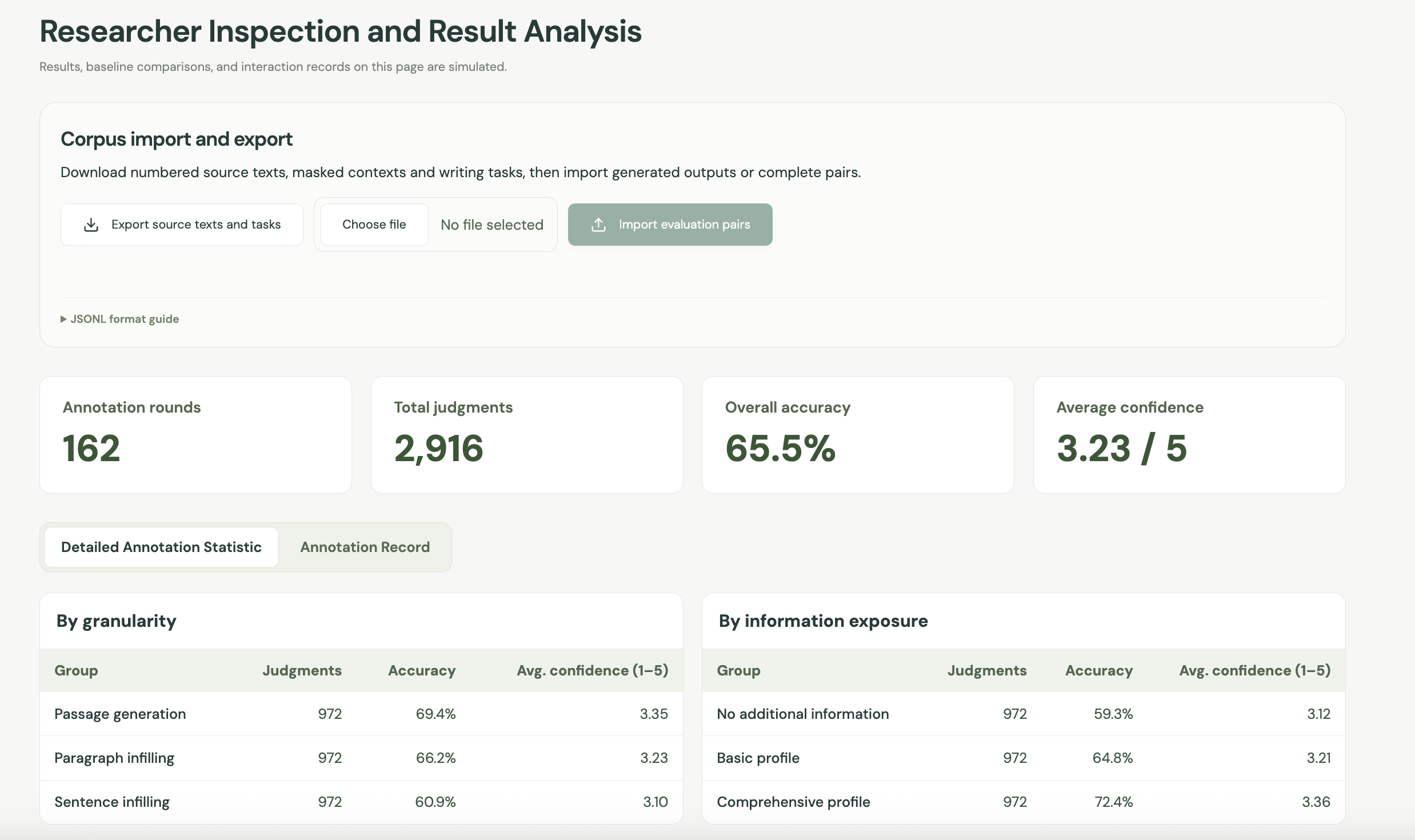}\par
  \vspace{2pt}
  {\small\bfseries (c) Researcher management page}
\end{minipage}
\caption{PTT-Lab web interfaces used in the demonstration.}
\Description{Three screenshots show the annotation setup form, a blinded comparison of two passages with confidence options, and the researcher interface for importing texts and reviewing summary results.}
\label{fig:demo}
\end{figure*}

\vspace{-3pt}
\subsection{Researcher-side Evaluation and Inspection}

\paragraph{Evaluation Setup.}
Researchers can configure evaluations by using existing datasets or importing external simulation outputs matched with authentic references for customized evaluations, with all evaluations following the same protocol.

\vspace{-3pt}
\paragraph{Interaction Capture.}
The backend records participant interactions throughout the annotation process. Session-level records include start and end times, per-item and total duration, page navigation, and focus changes. Reading interactions include scrolling, mouse trajectories, and text selections. When a selected text span remains stable and visible for at least three seconds, its content, character offsets in the original text, and duration are recorded as potential indicators of reading attention. All events are linked to participant and text, enabling chronological reconstruction of individual annotation sessions. These records provide behavioral cues rather than direct eye-tracking measurements.

\vspace{-2pt}
\paragraph{Risk-based Quality Assurance.}
The system identifies potentially suspicious behaviors through multiple signals: (1) \emph{insufficient engagement}, such as unusually short response times or consecutive rapid submissions with little corresponding reading activity; (2) \emph{suspicious external assistance}, such as repeated focus changes combined with anomalous copy-and-paste sequences; and (3) \emph{automated or scripted behavior}, such as browser automation or untrusted script events, abrupt mouse-position changes, and mechanically repeated interaction patterns. These signals serve as review cues rather than definitive evidence of misconduct.

\vspace{-2pt}
\paragraph{Researcher Inspection.}
The researcher interface connects annotation decisions, confidence, explanations, evidence spans, and synchronized interaction timelines. Researchers can inspect individual sessions, investigate flagged behaviors, and assess annotation reliability in context. Identification accuracy and confidence can also be stratified by text granularity, target author, simulation method, and information exposure level to support systematic analysis.

\vspace{-3pt}
\section{Demonstration}
The on-site demonstration will use a presenter-operated browser with preloaded simulation outputs to enable hands-on evaluation. It will showcase three workflows: (1) participant annotation through pairwise judgments; (2) researcher inspection of annotation results and interaction records; and (3) customized evaluation by importing external pairs. A demonstration video is also available for an overview of the platform.\footnote{\url{https://cloud.tsinghua.edu.cn/d/2972b60f7dba4a579c6d/}}

\vspace{-3pt}
\section{Conclusion}
The Personalized Turing Test provides a generalizable evaluation mechanism for individual simulation, using blind pairwise human judgments across multiple task granularities and controlled information exposure levels. PTT-Lab instantiates this mechanism in academic writing, providing the community with extensible infrastructure for human annotation, researcher inspection of judgments and interaction records, and subsequent analysis and research.

\section*{Ethical Use of Data and Informed Consent}
Public availability does not imply permission to redistribute full texts. The current release includes the GitHub repository and web platform, with only sample authentic--generated text pairs made publicly available. A broader dataset release is planned, subject to source licenses, attribution requirements, and quotation limits. Simulations are research artifacts, not statements endorsed by the named authors. The deployment protocol requires informed consent before collecting judgments and interaction traces, with disclosure of recorded events, access, retention, and withdrawal procedures. Researcher access is restricted; keystroke content and clipboard contents are not collected. This paper reports the framework and demonstration protocol, not participant-study findings or an ethics approval.

\vspace{-3px}
\setlength{\bibsep}{0pt}
\bibliographystyle{ACM-Reference-Format}
\bibliography{main}

@article{turing,
    author = {TURING, A. M.},
    title = {I.—COMPUTING MACHINERY AND INTELLIGENCE},
    journal = {Mind},
    volume = {LIX},
    number = {236},
    pages = {433-460},
    year = {1950},
    month = {10},
    issn = {0026-4423},
    doi = {10.1093/mind/LIX.236.433},
    url = {https://doi.org/10.1093/mind/LIX.236.433},
}

@misc{behaviorchain,
      title={How Far are LLMs from Being Our Digital Twins? A Benchmark for Persona-Based Behavior Chain Simulation}, 
      author={Rui Li and Heming Xia and Xinfeng Yuan and Qingxiu Dong and Lei Sha and Wenjie Li and Zhifang Sui},
      year={2025},
      eprint={2502.14642},
      archivePrefix={arXiv},
      primaryClass={cs.CL},
      url={https://arxiv.org/abs/2502.14642}, 
}

@inproceedings{oppu,
    title = "Democratizing Large Language Models via Personalized Parameter-Efficient Fine-tuning",
    author = "Tan, Zhaoxuan  and
      Zeng, Qingkai  and
      Tian, Yijun  and
      Liu, Zheyuan  and
      Yin, Bing  and
      Jiang, Meng",
    editor = "Al-Onaizan, Yaser  and
      Bansal, Mohit  and
      Chen, Yun-Nung",
    booktitle = "Proceedings of the 2024 Conference on Empirical Methods in Natural Language Processing",
    month = nov,
    year = "2024",
    address = "Miami, Florida, USA",
    publisher = "Association for Computational Linguistics",
    url = "https://aclanthology.org/2024.emnlp-main.372/",
    doi = "10.18653/v1/2024.emnlp-main.372",
    pages = "6476--6491"
}

@inproceedings{coresc,
    title = "Corpora for the Conceptualisation and Zoning of Scientific Papers",
    author = "Liakata, Maria  and
      Teufel, Simone  and
      Siddharthan, Advaith  and
      Batchelor, Colin",
    editor = "Calzolari, Nicoletta  and
      Choukri, Khalid  and
      Maegaard, Bente  and
      Mariani, Joseph  and
      Odijk, Jan  and
      Piperidis, Stelios  and
      Rosner, Mike  and
      Tapias, Daniel",
    booktitle = "Proceedings of the Seventh International Conference on Language Resources and Evaluation ({LREC}'10)",
    month = may,
    year = "2010",
    address = "Valletta, Malta",
    publisher = "European Language Resources Association (ELRA)",
    url = "https://aclanthology.org/L10-1440/"
}

@article{science,
author = {Fortunato, Santo and Bergstrom, Carl and Borner, Katy and Evans, James and Helbing, Dirk and Milojevic, Stasa and Petersen, Alexander and Radicchi, Filippo and Sinatra, Roberta and Uzzi, Brian and Vespignani, Alessandro and Waltman, Ludo and Wang, Dashun and Barabasi, Albert-Laszlo},
year = {2018},
month = {03},
pages = {eaao0185},
title = {Science of science},
volume = {359},
journal = {Science},
doi = {10.1126/science.aao0185}
}

@article{hyland,
  author   = {Ken Hyland},
  title    = {Stance and engagement: a model of interaction in academic discourse},
  journal  = {Discourse Studies},
  volume   = {7},
  number   = {2},
  pages    = {173-192},
  year     = {2005},
  doi      = {10.1177/1461445605050365},
  URL      = {
    https://doi.org/10.1177/1461445605050365
  }
}

@misc{jones2026large,
      title={Large Language Models Pass the Turing Test}, 
      author={Cameron R. Jones and Benjamin K. Bergen},
      year={2025},
      eprint={2503.23674},
      archivePrefix={arXiv},
      primaryClass={cs.CL},
      url={https://arxiv.org/abs/2503.23674}, 
}

@misc{jannai2023human,
      title={Human or Not? A Gamified Approach to the Turing Test}, 
      author={Daniel Jannai and Amos Meron and Barak Lenz and Yoav Levine and Yoav Shoham},
      year={2023},
      eprint={2305.20010},
      archivePrefix={arXiv},
      primaryClass={cs.AI},
      url={https://arxiv.org/abs/2305.20010}, 
}

@misc{botornotLancaster,
  author       = {{Bot or Not? Project Team}},
  title        = {Bot or Not? A Suite of Human--AI Perception Tests},
  howpublished = {Lancaster University},
  year         = {2026},
  url          = {https://wp.lancs.ac.uk/botornot/},
  note         = {Accessed November 17, 2026}
}

@inproceedings{hanschmann2022botorNot,
  author = {Hanschmann, Leon and Gnewuch, Ulrich and Maedche, Alexander},
  year = {2022},
  month = {09},
  pages = {618-621},
  title = {BotOrNot: A Platform for Conducting Experiments with Undisclosed Chat Agents},
  doi = {10.1145/3543758.3547517}
}

@misc{mcdonnellMinimalTuring,
  author       = {McDonnell, Kevin},
  title        = {Mcd79 Minimal Turing Experiment},
  year         = {2025},
  url          = {https://minturing.mcd79.com/},
  note         = {Accessed November 17, 2026}
}

@inproceedings{lamp,
    title = "{L}a{MP}: When Large Language Models Meet Personalization",
    author = "Salemi, Alireza  and
      Mysore, Sheshera  and
      Bendersky, Michael  and
      Zamani, Hamed",
    editor = "Ku, Lun-Wei  and
      Martins, Andre  and
      Srikumar, Vivek",
    booktitle = "Proceedings of the 62nd Annual Meeting of the {A}ssociation for {C}omputational {L}inguistics (Volume 1: Long Papers)",
    month = aug,
    year = "2024",
    address = "Bangkok, Thailand",
    publisher = "Association for Computational Linguistics",
    url = "https://aclanthology.org/2024.acl-long.399/",
    doi = "10.18653/v1/2024.acl-long.399",
    pages = "7370--7392"
}

@misc{interviewsim,
      title={InterviewSim: A Scalable Framework for Interview-Grounded Personality Simulation}, 
      author={Yu Li and Pranav Narayanan Venkit and Yada Pruksachatkun and Chien-Sheng Wu},
      year={2026},
      eprint={2602.20294},
      archivePrefix={arXiv},
      primaryClass={cs.CL},
      url={https://arxiv.org/abs/2602.20294}, 
}

@misc{personatwin,
      title={PersonaTwin: A Multi-Tier Prompt Conditioning Framework for Generating and Evaluating Personalized Digital Twins}, 
      author={Sihan Chen and John P. Lalor and Yi Yang and Ahmed Abbasi},
      year={2025},
      eprint={2508.10906},
      archivePrefix={arXiv},
      primaryClass={cs.CL},
      url={https://arxiv.org/abs/2508.10906}, 
}

@misc{pplug,
      title={LLMs + Persona-Plug = Personalized LLMs}, 
      author={Jiongnan Liu and Yutao Zhu and Shuting Wang and Xiaochi Wei and Erxue Min and Yu Lu and Shuaiqiang Wang and Dawei Yin and Zhicheng Dou},
      year={2026},
      eprint={2409.11901},
      archivePrefix={arXiv},
      primaryClass={cs.CL},
      url={https://arxiv.org/abs/2409.11901}, 
}

@misc{guo2026individualturingtestcase,
      title={Individual Turing Test: A Case Study of LLM-based Simulation Using Longitudinal Personal Data}, 
      author={Minghao Guo and Ziyi Ye and Wujiang Xu and Xi Zhu and Wenyue Hua and Dimitris N. Metaxas},
      year={2026},
      eprint={2603.01289},
      archivePrefix={arXiv},
      primaryClass={cs.CL},
      url={https://arxiv.org/abs/2603.01289}, 
}
\end{document}